\documentclass[journal]{IEEEtran}
\usepackage{amsmath,amssymb,booktabs,graphicx,cite,flushend}
\usepackage[table]{xcolor}
\usepackage{capt-of,tabularx,iftex}
\ifPDFTeX
  \newcommand{\tableface}{\fontfamily{phv}\selectfont}
\else
  \usepackage{fontspec}
  \newfontfamily\tableface{texgyreheros-regular.otf}[BoldFont=texgyreheros-bold.otf,ItalicFont=texgyreheros-italic.otf]
\fi
\definecolor{rInk}{HTML}{152C3C}
\definecolor{rTeal}{HTML}{0A7073}
\definecolor{rSlate}{HTML}{536874}
\definecolor{rTint}{HTML}{E8F2F0}
\usepackage[hidelinks,pdfauthor={Chi Kit Ng, Tianchun Wu, Siu Hing Lui, Hanlin Zhao, Jiachen Sun, Xiang Ji, and Hongliang Ren},pdftitle={EndoNav-RSI: Decision-Level Attribution of Autonomy in Self-Improving Robotic Endoscopy}]{hyperref}
\title{EndoNav-RSI: Decision-Level Attribution\\
of Autonomy in Self-Improving Robotic Endoscopy}
\author{Chi~Kit~Ng\textsuperscript{1*}, Tianchun~Wu\textsuperscript{1*}, Siu~Hing~Lui\textsuperscript{1}, Hanlin~Zhao\textsuperscript{1}, Jiachen~Sun\textsuperscript{2}, Xiang~Ji\textsuperscript{3}, and Hongliang~Ren\textsuperscript{1}%
\thanks{\textsuperscript{1}\,The Chinese University of Hong Kong}%
\thanks{\textsuperscript{2}\,The Sixth Affiliated Hospital of Sun Yat-sen University}%
\thanks{\textsuperscript{3}\,Department of Surgery, The Chinese University of Hong Kong}%
\thanks{\textsuperscript{*}\,Chi Kit Ng and Tianchun Wu contributed equally to this work and share first authorship.}%
\thanks{Corresponding author: Hongliang Ren.}}
\newcommand{\revised}[1]{#1}
\IEEEaftertitletext{\vspace{-9pt}}
\begin{document}
\bstctlcite{EndoNavBSTcontrol}
\maketitle
\begin{abstract}\relax
\revised{A robotic endoscope can return control to the operator when learned scores meet the stopping criteria or when a timer expires. Both handovers can earn the same task score. We present EndoNav-RSI, a framework for human-supervised recursive self-improvement (RSI) in robotic endoscopy. The Decision Attribution Harness (DAH) aligns images, commands, policy scores, and execution events with operator assessments. We scored 252 physical phantom trials and analyzed individual decisions in 63 synchronized recordings from three deployment batches. At impassable narrowings in the final feedback-revised batch, the operator judged six handovers appropriate. In those six trials, the learned disengagement score triggered all 60 disengagements, and the 75-s timeout triggered all six handovers. The only handover triggered by learned scores in that batch occurred in a trial with operator-reported passage. We classified the appropriateness of that handover as indeterminate. In fixed-weight replay, all eight handover candidates from the preceding batch remained eligible under the revised rule. In separate, non-randomized final batches, the feedback-revised controller succeeded in 19 of 21 trials and the success-only imitation learning controller in 8 of 21. Task success alone cannot establish whether the policy learned when to yield control.}
\end{abstract}


\begin{figure*}[!t]\centering
\includegraphics[width=\textwidth]{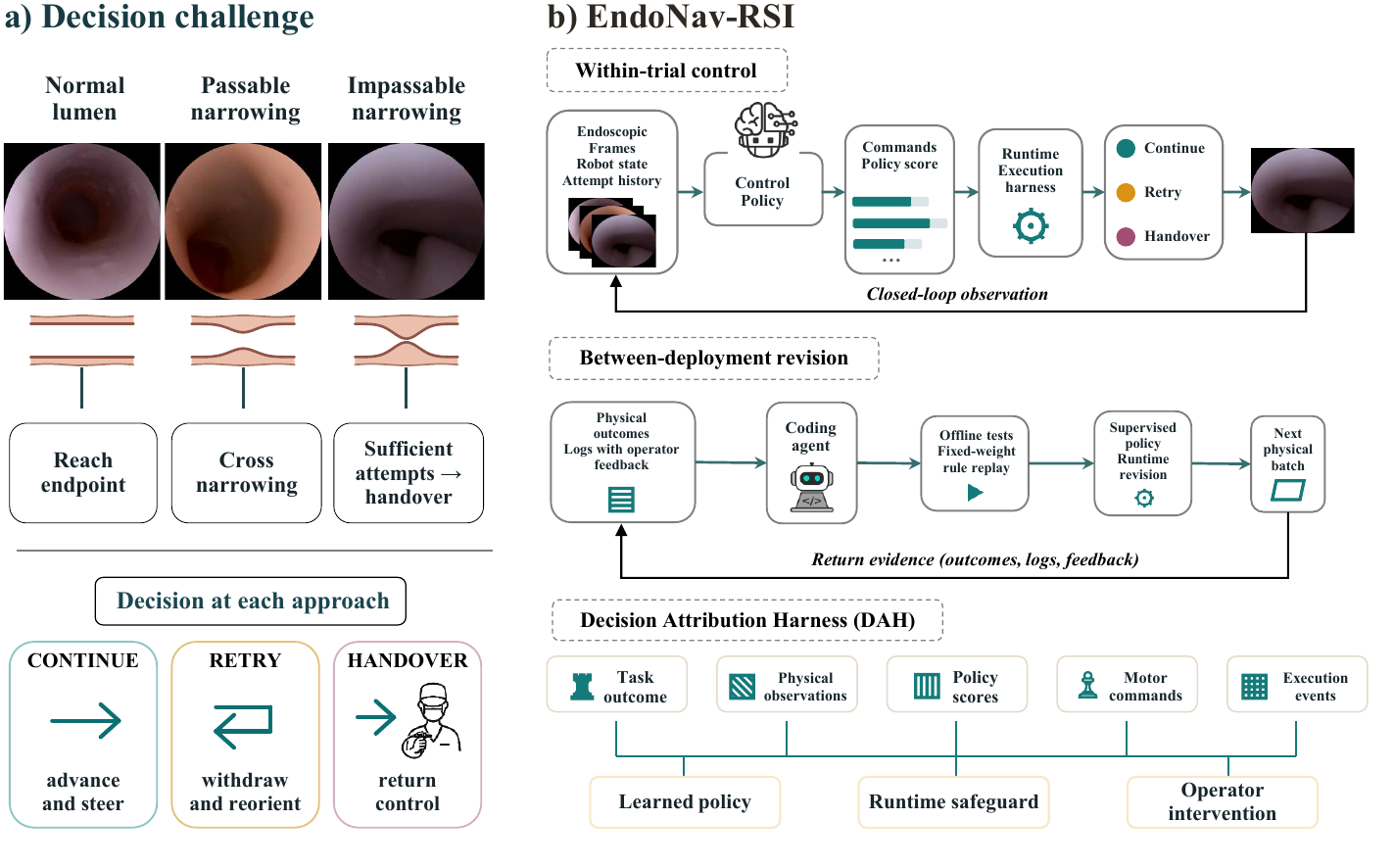}
\caption{\revised{\textbf{a)} At a narrowing, the robot can continue, withdraw and reorient for a retry, or hand over. A withdrawal can help the tip cross on its next approach. Success means reaching the endpoint in a normal lumen, crossing a passable narrowing, or yielding control after sufficient attempts at an impassable narrowing. \textbf{b)} EndoNav-RSI separates control during a trial from supervised revision between deployments. The Decision Attribution Harness links each action to its trigger and physical outcome.}}
\label{fig:challenge}\end{figure*}

\section{Introduction}
\revised{A robot navigating a confined space sometimes needs to move away from its goal to make progress. In robotic endoscopy, the view changes as the instrument bends and surrounding tissue deforms. Partial occlusion, abrupt changes in viewpoint, and narrow passages can obscure the lumen and impede advance~\cite{guo2023closed,lu2023autonomous,kit2025endovla,ng2026endovla}. A short withdrawal can restore the view and allow the tip to approach the opening from a new angle~\cite{ng2026multimodal,8423079}.}

\revised{At a narrowing, the controller can continue, retry, or hand over (Fig.~\ref{fig:challenge}a). A stalled tip might be misaligned, in contact with the wall, or facing an opening it cannot traverse. A withdrawal can begin a productive retry or end an unsuccessful attempt. What happened after previous approaches helps determine whether another attempt is worthwhile.}

\begin{figure*}[t]\centering
\includegraphics[width=\textwidth]{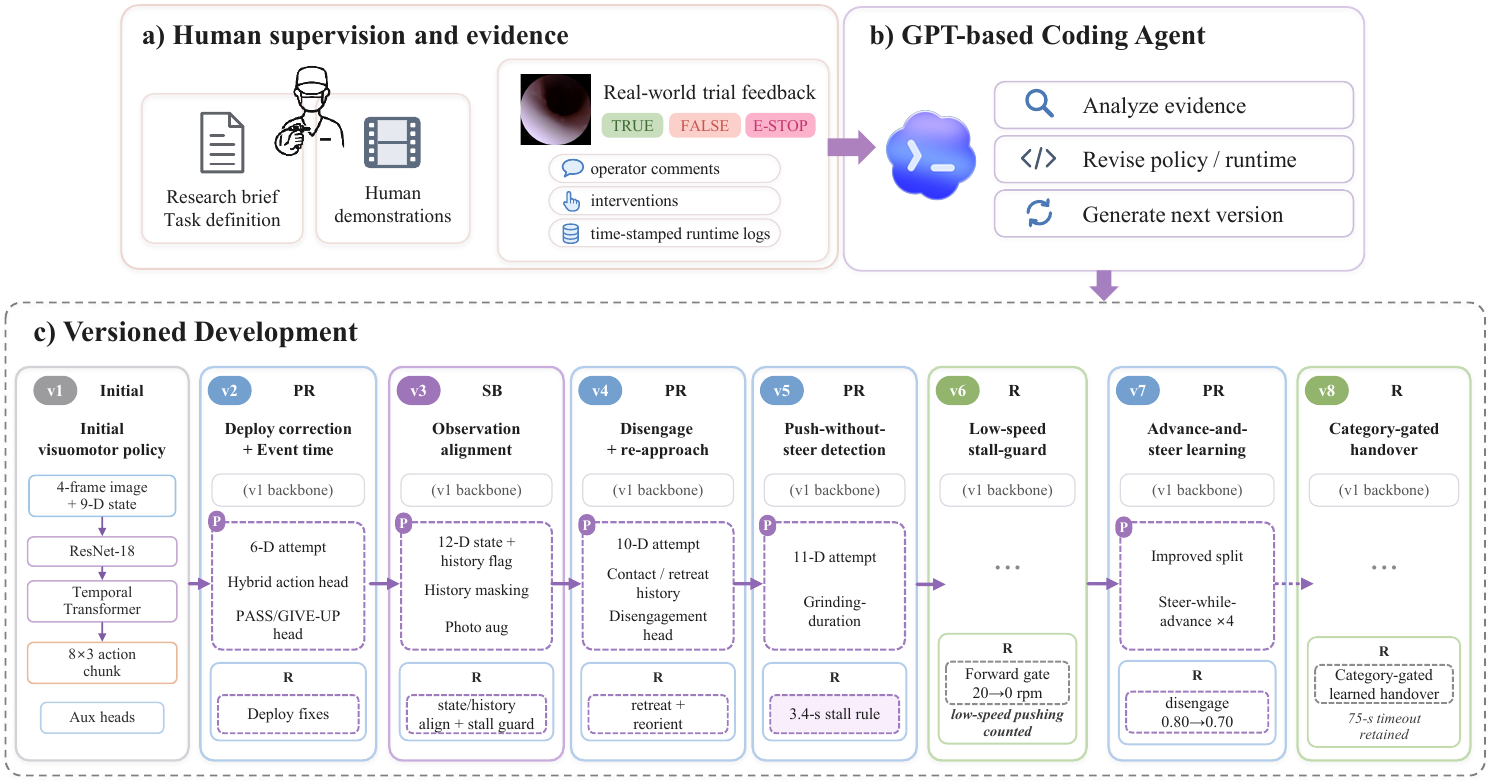}
\caption{\revised{Controller revision in EndoNav-RSI. \textbf{a)} Humans define the task and provide demonstrations. The operator scores trials and can initiate an emergency stop (E-STOP). \textbf{b)} OpenAI Codex uses trial outcomes, operator comments, interventions, and runtime logs to propose changes for supervised deployment. \textbf{c)} The sequence runs from the RSI-v1 pilot to RSI-v8. P denotes a policy change, R a runtime change, PR a change to both, and SB the shared RSI-v3 baseline. In RSI-v7, training gave fourfold weight to simultaneous steering and advance during the approach. RSI-v6 and RSI-v8 changed the runtime while retaining the preceding policy weights.}}
\label{fig:versioned-development}\end{figure*}

\revised{Navigation policies generate steering and insertion commands~\cite{guo2023closed,martin2020enabling,ng2025contact}. Recovery policies help stalled robots resume motion~\cite{8423079}, and failure predictors estimate the risk of unsuccessful execution~\cite{huang2026failure,gu2025safe}. Runtime safeguards and human supervisors can also interrupt motion~\cite{yang2017medical,van2025real,banach2025conditional,tan2025safe}. Even when a warning precedes withdrawal, the sequence alone tells us little about what triggered the action or whether it restored progress.}

\revised{Knowing the trigger matters for recursive self-improvement (RSI). Between deployments, a coding agent can revise both the policy and the rules that act on its predictions. If a timer returns control while the policy still favors passage, the next revision could examine how the policy represents stalled progress. If the policy signals failure early and the robot keeps advancing, the execution rule deserves scrutiny. Both trials could earn the same score for an appropriate handover. If the operator had to intervene earlier, the trial might have ended before either mechanism had a chance to act.}

\revised{Consider a passable narrowing. The operator reports that the tip crossed and then stopped. Passage settles the task score, but judging a subsequent handover requires knowing where the tip was when the controller acted and what the task required after crossing. At an impassable narrowing, the operator can judge a handover appropriate while its trigger remains unclear.}

\revised{EndoRSI examined how physical feedback can guide a coding agent in revising an endoscopic controller under human supervision~\cite{ng2026endorsi}. As the policy and its execution rules evolve together, a change in task success leaves open which decisions changed and why. \emph{When a revised controller retries or hands over, what triggered the decision, and did the physical situation warrant it?}}

\begin{figure*}[t]\centering
\includegraphics[width=\textwidth]{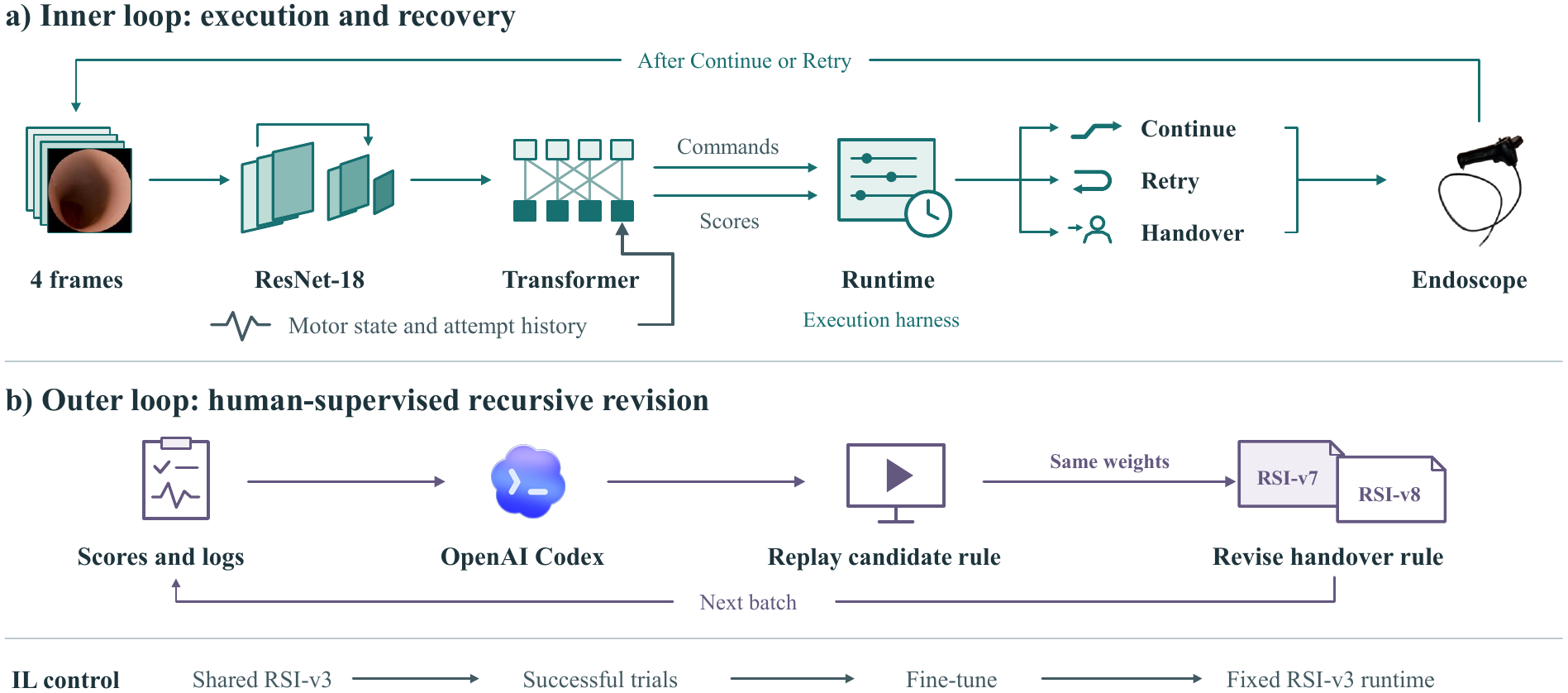}
\caption{How decisions are made within a trial and how the controller changes between deployments. \textbf{a)} The policy uses endoscopic images, robot state and attempt history to predict actions and scores. The execution runtime governs recovery and handover. Continue includes steering and forward motion under policy control. \textbf{b)} Under human supervision, the coding agent uses physical evidence to revise the feedback branch. The IL branch updates the policy from successful rollouts with a fixed runtime. The instrument photograph is adapted from EndoRSI, Supplementary Fig.~1~\cite{ng2026endorsi}.}
\label{fig:framework}\end{figure*}

\revised{EndoNav-RSI separates control during a trial from supervised revision between deployments (Fig.~\ref{fig:challenge}b). A policy proposes motor commands and a runtime decides when to interrupt them. The operator can interrupt execution and scores the outcome. A coding agent uses this evidence to propose changes to the policy, the runtime, or both (Fig.~\ref{fig:versioned-development}).}

\revised{The Decision Attribution Harness (DAH) aligns operator assessments with images, tip motion, scores, commands, and execution events. We trace actions to their triggers and examine the physical response. Fixed-weight replay tests whether the revised rule would accept earlier handover candidates.}

\revised{We scored task outcomes in 252 physical phantom trials and examined individual decisions in a subset of 63 trials with synchronized recordings. Starting from a shared checkpoint, one branch used physical feedback to revise the policy and runtime. A historical comparator used success-only imitation learning (IL) to update the policy under a fixed runtime.}

\revised{We make three main contributions.}

\begin{enumerate}
\item \revised{\textbf{Decision-level evaluation of autonomy.} We distinguish continuation, retry, and handover decisions and identify their execution sources. Where passage timing can be established, we examine whether withdrawal preceded or followed successful traversal.}
\item \revised{\textbf{Fixed-weight rule replay.} We combine the DAH with fixed-weight replay to distinguish the trigger of an action on the robot from its eligibility under a revised rule.}
\item \revised{\textbf{Empirical characterization of decision--outcome discrepancies.} We show how learned scores can trigger repeated disengagements before a timeout returns control. We also examine a successful crossing that left the appropriateness of handover unresolved.}
\end{enumerate}

\section{Related Work}
\subsection{Autonomous Endoscopic Navigation and Recovery}

\revised{Magnetically actuated flexible endoscopes and automated colonoscope insertion systems have demonstrated navigation under robot control~\cite{slawinski2018autonomously,martin2020enabling,kume2026vitro}. Steering signals can come from lumen segmentation or monocular depth estimates combined with shape planning~\cite{guo2023closed,lu2023autonomous}. EndoSLAM and Endomapper provide camera-motion and scene-geometry data, while a colonoscopy simulator and a physical data-acquisition platform support complementary evaluations~\cite{ozyoruk2021endoslam,azagra2023endomapper,ji2026arcgym,kapuria2026openrc}.}

\revised{Contact sensing and contact-aided learning can guide steering in deformable environments~\cite{wang2024miniature,ng2025contact,corsi2023constrained}. Navigation policies also use action chunking, world models, and scene context~\cite{11777260,lin2026endowam,11777392}. Local recovery policies help stalled robots resume navigation~\cite{8423079}, while tracking and target reacquisition help steer an endoscope toward a target~\cite{kit2025endovla,ng2026endovla}. Multimodal progress-residual fusion uses images, commands, and tip motion to anticipate operator retreat~\cite{ng2026multimodal}. We follow the tip through the next approach to assess whether withdrawal led to renewed progress, another stall, or handover.}

\subsection{Failure Prediction and Autonomous Handover}

\revised{Interactive imitation learning uses expert corrections or interventions to improve policy behavior in states encountered during autonomous execution~\cite{ross2011reduction,kelly2019hg}. Perturbing expert demonstrations can expose the learner to recovery actions~\cite{laskey2017dart}. A policy can also request supervision based on novelty and risk~\cite{pmlr-v164-hoque22a}. In endoscopy, intervention-based reinforcement learning uses human feedback to guide navigation, while bronchoscopic co-pilots share control with a supervising operator~\cite{tan2025safe,zhang2024ai,van2025real,banach2025conditional}.}

\revised{Surgical failure monitors compare the current scene with short-term predictions conditioned on an action~\cite{huang2026failure}. Multitask detectors for vision-language-action (VLA) policies estimate failure risk from policy features~\cite{gu2025safe}. RESCUE evaluates the utility of alarm-triggered interventions by branching from saved simulator and policy states~\cite{ahmedt2026rescue}. HarnessWAM uses progress estimates to trigger deliberation during execution for verification or recovery~\cite{gu2026harnesswam}. In a physical trial, we can ask what initiated the handover and how the endoscopic view and tip motion changed around that event.}

\begin{figure}[t]\centering
\includegraphics[width=\columnwidth]{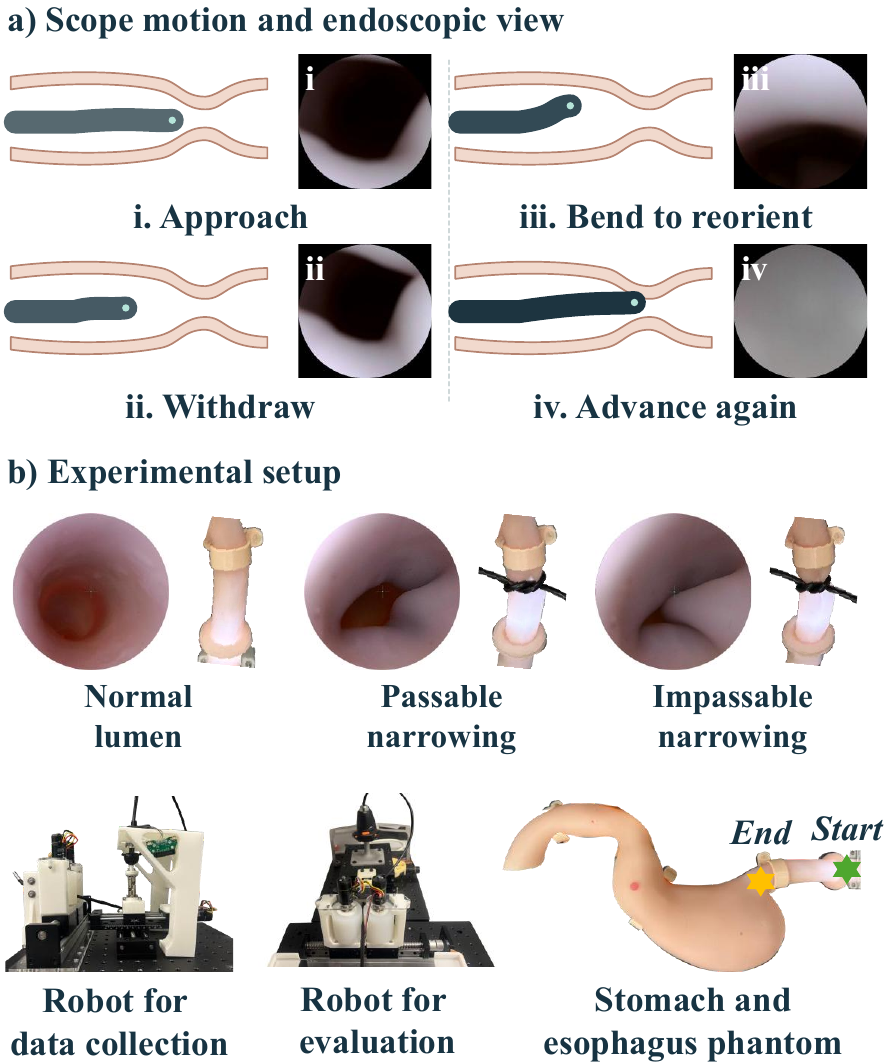}
\caption{\textbf{a)} An unsuccessful RSI-v8 attempt at an impassable narrowing. The views at 2.5, 4.0, 5.0, and 9.0~s correspond to advance (i), withdrawal (ii), bending with insertion paused (iii), and renewed advance (iv). The outlines illustrate commands, not measured tip poses. The trial included three disengagements and no handover during the recording. \textbf{b)} The endoscopic views and silicone specimens show, from left to right, a normal lumen, a passable narrowing, and an impassable narrowing. The lower row shows the demonstration robot, the separate robot used to evaluate both branches, and the stomach and esophagus phantom. Green and gold stars mark the start and end of the path, respectively.}
\label{fig:setup}\end{figure}

\subsection{Recursive Policy Improvement}

\revised{Language models have generated executable policies, reward functions and simulation-to-hardware transfer settings~\cite{liang2023code,ma2024eureka,Ma-RSS-24}. Execution feedback can inform subsequent plans or policy revisions~\cite{huang2022inner,pmlr-v229-liu23g,shinn2023reflexion,ying2025roboinspector}. Robot-generated data can also support continued improvement across deployments~\cite{bousmalis2024robocat}.}

\revised{Recent agents revise robot policies in response to failures on physical hardware~\cite{xiao2026enpire,wang2026pyrua,wang2026sear,li2026embodiedevo}. Work on code repair and research automation examines how the outcome of one proposal guides the next~\cite{aphale2026rethinking,lu2026towards}. EndoRSI applies this process to endoscopic insertion~\cite{ng2026endorsi}. EndoNav-RSI examines how a revision changes the conditions under which the controller acts on a prediction.}

\subsection{Evaluation and Attribution of Robotic Autonomy}

\revised{Physical task outcomes are widely used in autonomous surgical robotics, including suturing and anastomosis~\cite{shademan2016supervised,saeidi2022autonomous}. Demonstration-driven surgical policies and medical robot datasets broaden the tasks and embodiments available for evaluation~\cite{kim2025srt,nelson2026open}. Task outcomes also allow comparisons across action representations, generative policies, and sources of demonstrations~\cite{Zhao-RSS-23,chi2025diffusion,pmlr-v164-mandlekar22a}. A complementary question concerns who made the decisions that led to completion. Studies of surgical subtasks and human interaction with automation examine how decision authority is divided between people and machines~\cite{nagy2022performance,parasuraman2000model,yang2017medical}.}

\revised{SafeVLA-Bench evaluates safety separately from task completion~\cite{fan2026safevla}. In endoscopy, a similar need to separate evaluation criteria arises when the tip stops at a narrowing. A learned prediction, a timeout, and an operator intervention can all end autonomous motion. We identify which of these occurred and examine whether the physical circumstances warranted the decision.}

\section{Methods}

\subsection{Problem Formulation}
\revised{At each control step we describe the executed high-level decision as
\begin{equation}
 d_t\in\{\text{Continue},\text{Retry},\text{Handover}\}.
 \label{eq:decision}
\end{equation}
Continue keeps the current approach under policy control, including steering and advance. Retry comprises withdrawal, reorientation, and a renewed approach. Handover returns control to the operator. These labels describe the behavior of the complete controller. The transformer itself predicts motor commands and auxiliary scores.

The policy observes
\begin{equation}
 o_t=(I_{t-3:t},s_t,a_{t-H:t-1},m_t),
 \label{eq:obs}
\end{equation}
where \(I_{t-3:t}\) denotes four endoscopic frames, \(s_t\) is robot state, \(a_{t-H:t-1}\) are the preceding \(H\) bins of signed motor commands, and \(m_t\) summarizes the current attempt. We write policy inference and execution as
\begin{align}
 (\hat a_t,z_t) &= \pi_\theta(o_t), \\
 (a_t,d_t) &= \mathcal{R}(\hat a_t,z_t,o_t).
 \label{eq:hybrid}
\end{align}
The policy proposes a sequence of actions \(\hat a_t\) and scores \(z_t\). The runtime \(\mathcal{R}\) uses these predictions, its timers, and the current stage of recovery to select the command \(a_t\) and decision \(d_t\). A manual interruption of autonomous motion is an \emph{operator emergency stop}. Each deployed version \(\mathcal{P}_k=(\theta_k,\mathcal{R}_k)\) pairs policy weights \(\theta_k\) with a runtime \(\mathcal{R}_k\) (Fig.~\ref{fig:framework}a).}

\revised{Fixed-weight replay (Section~\ref{sec:fixed-weight-replay}) tests how a change in the runtime affects the response to the same predictions.}

\revised{The operator assigned one outcome per trial. Success required reaching the designated endpoint in a normal lumen or crossing a passable narrowing on any approach. At an impassable narrowing, the operator judged whether the robot had made sufficient attempts before it stopped advancing and handed over. The operator could also interrupt execution, for example if the tip kept pushing against a wall. We distinguished these emergency stops from unfinished trials and counted both as unsuccessful.

A trial can include both a successful crossing and a handover. Passage settles the task score, leaving the timing of the handover open to assessment.}

\subsection{Robotic Platform and Demonstration Dataset}
\revised{We collected teleoperated demonstrations on one robotic endoscope and evaluated both controller branches on a second endoscope (Fig.~\ref{fig:setup}b). The evaluation robot accepts three signed velocity commands. One advances or withdraws the shaft. The other two bend the tip along orthogonal axes. By pausing insertion while bending, the controller can change the approach angle before advancing again.

Each of the 42 final trials included a \(480\times480\) endoscopic video. We recorded commanded motor velocities and estimated insertion displacement by integrating the commanded insertion velocity from the start of each recording. Electromagnetic tracking provided an independent measure of tip motion whenever the tracking signal was valid. The operator supplied the passage label. We used the signed motor commands and runtime events to determine how the robot withdrew or handed over.

Before each trial, the operator designated an endpoint for normal navigation, manually checked passage for a passable narrowing, or prepared a narrowing intended to prevent passage under autonomous control. The assigned condition determined the scoring criterion and was withheld from the policy. The handheld controller allowed the operator to interrupt autonomous motion independently of the handover rule.}

\revised{A passable narrowing rewards traversal after one or more approaches. An impassable narrowing rewards timely handover after sufficient attempts.}

\revised{We trained the policy on teleoperated demonstrations to predict motor commands and the outcomes of attempts at narrowings. The 1,500 trajectories contained 900,266 aligned image--action pairs over 13.81~h. The 600 intestinal trajectories were evenly divided among normal navigation, successful crossing, and unsuccessful crossing. The corresponding counts for the 900 gastric trajectories were 250, 332, and 318.

Successful crossings took a median of 47.8~s, compared with 24.5~s for unsuccessful attempts. The 75th percentile for successful crossings was 67.4~s. A short time limit could therefore interrupt an approach that was still making progress. These durations informed the time allowed for autonomous navigation.

Of these 1,500 trajectories, the shared RSI-v3 split assigned 1,054 to training, 131 to validation and 315 to held-out sessions. The RSI-v7 split assigned 954, 131 and 415 to those roles. RSI-v8 reused the RSI-v7 weights.}

\subsection{Attempt-Aware Navigation Policy}
\revised{The tip can return to nearly the same view after several unsuccessful approaches. To distinguish a first approach from a return to the same obstruction, the policy combines a short visual history with robot state, recent commands, and a summary of the current attempt. An 18-layer residual network (ResNet-18)~\cite{he2016deep} encodes four endoscopic frames sampled approximately 200~ms apart. A four-layer transformer of width 256 combines these inputs.

The 12-dimensional robot state includes recent tip motion, estimated changes in motor position, elapsed time, retraction status, a contact proxy, and three flags for signal or history availability. The dimensionless contact proxy combines forward actuation with evidence of stalled insertion or limited tip motion. Eight consecutive 200-ms bins of signed commands on three axes provide 24 values describing the motion requested by the controller.

The IL-v8 attempt descriptor has six entries. They summarize attempt age, tip displacement since the attempt began and over the last 5~s, recent forward duty, withdrawal count, and mean contact proxy. RSI-v7 and RSI-v8 extend this descriptor to 11 entries to capture how the approach has changed. The five additional features are time above the contact proxy threshold, time since withdrawal, attempt index, change in bending configuration since withdrawal, and time spent pushing with little steering.

The policy predicts eight future command bins. It regresses insertion speed and predicts one of nine signed levels plus an offset for each bending axis. Nominal speed limits are 60 revolutions per minute (rpm) for insertion and 120~rpm for bending.}

\subsection{Hybrid Recovery and Handover Controller}
\revised{IL-v8 detects a stall when the tip moves little during forward actuation and responds with a 1.5-s withdrawal at 40~rpm. RSI-v8 also considers whether the tip is steering as the robot continues to push. Its recovery routine pairs a short withdrawal with a change in tip orientation before the next approach.}

\revised{In RSI-v8, the runtime interrupts insertion when the contact proxy remains at or above 0.60 for 2.8~s or when forward loading persists with little steering for 3.4~s. A learned disengagement score of at least 0.70 can trigger an earlier withdrawal once the contact proxy has remained at or above 0.60 for 1~s. The robot withdraws for 0.6~s at 27~rpm and then bends the tip with insertion paused. The runtime waits at least 3~s from the start of the most recent withdrawal before triggering another disengagement. A \emph{withdrawal} is backward motion of the shaft. The policy can command it directly. We count a \emph{disengagement} only when the runtime triggers and logs a recovery event.}

\revised{Two policy outputs inform handover. The category head predicts normal navigation, successful crossing, or failed crossing. We denote the softmax score for the failed-crossing class by \(q\). The training label describes the outcome of a demonstration. The operator assigns passability independently during setup.

The event-time head predicts when a narrow-lumen demonstration will end in passage or abandonment. We model these as competing events~\cite{lee2018deephit}. For each event, the head assigns probability mass to eight 5-s bins over a 40-s horizon. A separate class represents neither event occurring within that horizon. Summing the eight bins for each event gives \(P_{\rm pass}\) and \(P_{\rm give}\). The runtime computes the relative stop score
\[
 p_{\rm stop}=\frac{P_{\rm give}}{P_{\rm give}+P_{\rm pass}+10^{-6}} .
\]
Even if both events have low probability, \(p_{\rm stop}\) can be high when abandonment is more likely than passage. At each handover check, the runtime updates the smoothed score \(h\) with weight 0.15 on the current \(p_{\rm stop}\). Let \(S\) indicate that \(h>0.95\) has held for at least 4~s.\par Recording time starts with video acquisition. The runtime resets its attempt clock when autonomous control is enabled. Attempt age \(\tau_t\) continues to increase during withdrawal and reorientation. RSI-v8 initiates handover when the following condition holds
\begin{equation}
 H_8 =
 \underbrace{(\tau_t\geq17\,\mathrm{s})\land S\land(q\geq0.50)}_{\text{Learned handover}}
 \;\lor\;
 \underbrace{(\tau_t\geq75\,\mathrm{s})}_{\text{Runtime timeout}}.
\label{eq:gate}\end{equation}
A \emph{learned handover} occurs when the runtime acts on learned scores. A \emph{timeout handover} occurs when the timer triggers the return of control. IL-v8, RSI-v7, and RSI-v8 shared the 17-s minimum attempt duration and the 75-s timeout. Only RSI-v8 also required a failed-crossing score of at least 0.50 for learned handover. In all three controllers, the timeout permits handover regardless of the scores. When both conditions hold at the same check, the runtime assigns the trigger to the learned pathway. Withdrawal and reorientation take priority over handover checks, so the timeout can take effect later than 75~s. On handover, the robot briefly withdraws and then sets all autonomous commands to zero.}

\subsection{Decision Attribution Harness}
\revised{A withdrawal can begin a retry or accompany a handover. To distinguish the two, the DAH links the command to the event that initiated it and the motion that followed. We select events by trial identifier and recording boundaries, align images, tip motion, commands, and policy scores by timestamp, and link the events to the operator's trial assessment. We represent each decision as
\begin{equation}
 e_i=(t_i,d_i,g_i,x_i,y_i,c_i).
 \label{eq:event-record}
\end{equation}
Here \(t_i\) is the event time, \(d_i\) the decision, \(g_i\) the trigger, \(x_i\) the physical evidence, \(y_i\) the trial outcome, and \(c_i\) the assessment of the decision. The runtime log identifies whether a learned score or a predefined rule initiated the action. An operator emergency stop can be identified from the trial label even when its exact time is unknown. In that case we leave \(t_i\) unspecified.

To assess a decision, we compare the action with the images, commands, tip motion, and operator notes. We distinguish \(c_i\in\{\text{appropriate},\text{inappropriate},\text{indeterminate}\}\) from the task outcome. At an impassable narrowing, the operator judges whether the robot made sufficient attempts and handed over appropriately. At a passable narrowing, the operator's confirmation of crossing settles the task outcome but leaves the timing of a subsequent handover open to examination. We use \emph{indeterminate} when the evidence is insufficient to resolve that question.}

\subsection{Fixed-Weight Counterfactual Rule Replay}
\label{sec:fixed-weight-replay}
\revised{A high stop score in RSI-v7 could coincide with a low failed-crossing score. The coding agent proposed requiring agreement between the two. Two alternative training changes aimed at improving advance after withdrawal reduced steering recall offline. RSI-v8 added the category check while retaining the RSI-v7 weights (\(\theta_8=\theta_7\), \(\mathcal{R}_8\ne\mathcal{R}_7\)).

For each RSI-v7 handover candidate within a trial recording, we asked whether the RSI-v8 rule would accept it at the same instant. We held the scores, attempt age, and time above threshold fixed. Replay can establish whether a candidate remains eligible. It cannot reveal how the robot would move, or what it would see next, if a different command were issued.

The RSI-v8 runtime checks the category score before the minimum attempt age and logs the first category rejection per controller instance. A rejection can therefore appear in the log before a handover is possible.}

\subsection{Human-Supervised Recursive Self-Improvement}
\label{sec:supervised-rsi}
\revised{The two branches started from the same RSI-v3 checkpoint. They differed in the evidence available for the next revision and in which parts of the controller could change. In the feedback branch, OpenAI Codex reviewed successful and unsuccessful trials, operator comments, interventions, and runtime logs. Under human supervision, the agent tested proposed changes to the policy inputs, training objective, or execution rules offline before preparing the next deployment (Fig.~\ref{fig:framework}b).

In two revisions, the agent changed the runtime while retaining the preceding policy weights. RSI-v6 extended stall detection to low-speed advance. RSI-v8 added the category condition for learned handover and retained the 75-s timeout (Fig.~\ref{fig:versioned-development}).

The IL branch kept the RSI-v3 runtime throughout. At each round, we fine-tuned the previous policy on the cumulative set of successful trials from RSI-v3 and preceding IL deployments. A handover judged appropriate by the operator also counted as success. For IL-v8, this set comprised 48 trials and 8,177 aligned records. Each round used four epochs and a batch size of 32.}

\section{Physical Evaluation}

\begin{figure*}[!t]\centering
\includegraphics[width=\textwidth]{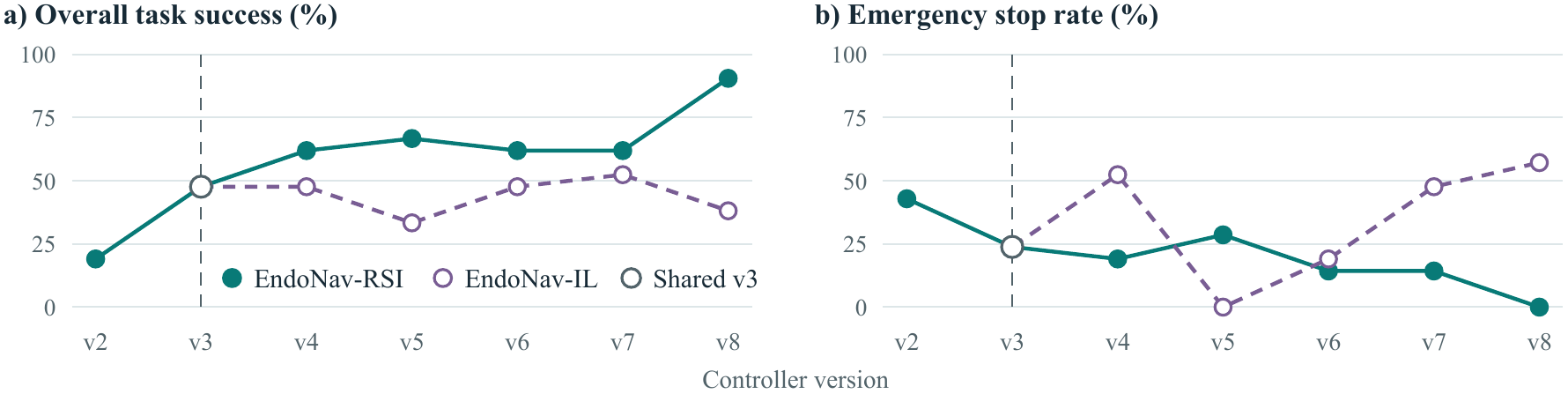}
\caption{\revised{Performance across historical deployments. \textbf{a)} Task success. \textbf{b)} Operator emergency stop rate (ESR). EndoNav-RSI and EndoNav-IL denote the feedback and success-only IL branches. Each point represents 21 trials, seven per condition. The two branches share the RSI-v3 trials and then follow separate development histories.}}
\label{fig:revision-history}\end{figure*}

\subsection{Experimental Protocol and Metrics}
We asked how task outcomes varied across controller revisions and what triggered handover when autonomous motion ended. We scored 252 physical phantom trials. For decision-level analysis, we used synchronized recordings from 63 of those trials, comprising all 21 trials from each of RSI-v7, RSI-v8, and IL-v8. RSI-v7 supplied the candidates for fixed-weight replay. The two final deployments, RSI-v8 and IL-v8, provide a historical comparison of handover triggers and the time available for a learned decision.

RSI-v1 served as a pilot. We scored seven deployments in the feedback branch (RSI-v2 through RSI-v8) and five in the IL branch (IL-v4 through IL-v8). Each deployment included seven trials per condition. The two branches shared the RSI-v3 trials, which we counted once. We evaluated RSI-v8 on September 17--18 and IL-v8 on October 3, 2026.

For each success proportion we calculated a two-sided 95\% Wilson score confidence interval (CI) using the trial as the unit of analysis~\cite{brown2001interval}. Each condition contributed equally. The branches ran in separate, unpaired sessions without randomization or interleaving. Earlier trials could guide later revisions. The intervals describe within-batch binomial uncertainty and exclude variation across sessions or operators.

\revised{Task success rate (TSR) and emergency stop rate (ESR) measure the fractions of trials meeting the task criterion and ending in operator emergency stops, respectively. At impassable narrowings, learned handover success rate (LHSR) is the fraction of trials ending in an appropriate learned handover. We report appropriate timeout handovers separately (Table~\ref{tab:decision-metrics}).

Passage timestamps and independent assessments of handover appropriateness were unavailable for some trials. We therefore examined the temporal relationship between recovery, passage, and handover in individual recordings where these events could be aligned.

For each RSI-v8 trial at an impassable narrowing, we counted disengagements from recording onset until handover or recording end. We used the time-stamped events to identify the triggers of disengagement and handover separately. At each timeout, we also asked whether the recorded stop score satisfied \(S\) without the category check. We treated disengagements as repeated events within a trial.

The decision opportunity rate at 17~s (\(\mathrm{DOR}_{17}\)) measures how often execution reached the minimum attempt age for a learned handover. For \(N_{\mathrm{imp}}\) impassable trials, we define
\begin{equation}
\mathrm{LHSR}=\frac{N_{\mathrm{LH,app}}}{N_{\mathrm{imp}}},\qquad
 \mathrm{DOR}_{17}=\frac{N_{\tau\geq17\,\mathrm{s}}}{N_{\mathrm{imp}}}.
 \label{eq:decision-metrics}
\end{equation}
Here \(N_{\mathrm{LH,app}}\) counts learned handovers judged appropriate and \(N_{\tau\geq17\,\mathrm{s}}\) counts trials reaching 17~s after the first zero on the attempt clock within each recording. Reaching 17~s satisfies only the time condition in (\ref{eq:gate}).}

\begin{table}[!t]\centering
\caption{\revised{Decision-level metrics at impassable narrowings. Each denominator includes all seven trials. DOR$_{17}$ measures the time condition only.}}
\label{tab:decision-metrics}
{\normalfont\fontsize{8.4}{10.0}\selectfont\setlength{\tabcolsep}{3pt}
\begin{tabular*}{\linewidth}{@{\extracolsep{\fill}}lcccc@{}}
\toprule
Controller & TSR $\uparrow$ & LHSR $\uparrow$ & DOR$_{17}$ & Timeout$^{a}$ \\
\midrule
IL-v8 & 0/7 & 0/7 & 0/7 & 0/7 \\
RSI-v7 & 1/7 & \textbf{1/7} & 6/7 & 0/7 \\
RSI-v8 (ours) & \textbf{6/7} & 0/7 & 7/7 & 6/7 \\
\bottomrule
\end{tabular*}\par\smallskip
{\fontsize{7.6}{9}\selectfont\color{rSlate}\raggedright
$^{a}$Operator-rated appropriate handovers triggered by timeout.\par}}

\end{table}

\subsection{Controller Development Trajectories}

\begin{table}[!t]\centering
\caption{Development history of the feedback and success-only IL branches. Each scored batch contains 21 trials.}
\label{tab:hist}
{\raggedright\tableface\color{rInk}
\fontsize{7.5}{9.4}\selectfont\setlength{\tabcolsep}{1.4pt}
\begin{tabular*}{\linewidth}{@{}l@{\extracolsep{\fill}}ccccc@{\hspace{2.5mm}}ccccc@{}}
\toprule
&\multicolumn{5}{c}{\textbf{EndoNav-RSI}}&\multicolumn{5}{c}{\textbf{EndoNav-IL}}\\
\cmidrule(lr){2-6}\cmidrule(l){7-11}
Version & N$\uparrow$ & P$\uparrow$ & I$\uparrow$ & All$\uparrow$ & ES$\downarrow$ & N$\uparrow$ & P$\uparrow$ & I$\uparrow$ & All$\uparrow$ & ES$\downarrow$\\
\midrule
2 & 0 & 2 & 2 & 4 & 9 & \multicolumn{5}{c}{\textemdash} \\
3\textsuperscript{a} & \textbf{7} & 3 & 0 & 10 & 5 & \multicolumn{5}{c}{\textemdash} \\
4 & 4 & 4 & 5 & 13 & 4 & \textbf{7} & \textbf{3} & 0 & 10 & 11 \\
5 & 6 & \textbf{7} & 1 & 14 & 6 & 6 & 1 & 0 & 7 & \textbf{0} \\
6 & \textbf{7} & 4 & 2 & 13 & 3 & \textbf{7} & \textbf{3} & 0 & 10 & 4 \\
7 & \textbf{7} & 5 & 1 & 13 & 3 & \textbf{7} & 2 & \textbf{2} & \textbf{11} & 10 \\
\specialrule{0.32pt}{1.4pt}{1.4pt}
8 & 6 & \textbf{7} & \textbf{6} & \textbf{19} & \textbf{0} & \textbf{7} & 1 & 0 & 8 & 12 \\
\bottomrule
\end{tabular*}
\smallskip\par\fontsize{7.5}{9.2}\selectfont\color{rSlate}
N, P and I are successes out of seven for normal, passable and impassable trials. All and ES count successes and operator emergency stops out of 21. Bold marks each column's best value, including ties. The thin rule separates the final deployments.
\textsuperscript{a}Shared starting batch (RSI-v3).\par}

\end{table}

\revised{The two deployments with no operator emergency stops had very different task outcomes (Fig.~\ref{fig:revision-history}, Table~\ref{tab:hist}). IL-v5 and RSI-v8 each reached the normal endpoint in six of seven trials. Across the two narrowing conditions, IL-v5 met the task criterion only once in 14 trials, whereas RSI-v8 did so in 13. The absence of an emergency stop alone gave little indication of how the robot handled a narrowing.}

\revised{Neither branch improved steadily. RSI-v8 completed six more tasks than RSI-v7 despite using the same policy weights. We examine the revised handover rule separately in Section~\ref{sec:rule-result}.}

\subsection{Condition-Specific Task Performance}
\begin{figure}[t]\centering
\includegraphics[width=\columnwidth]{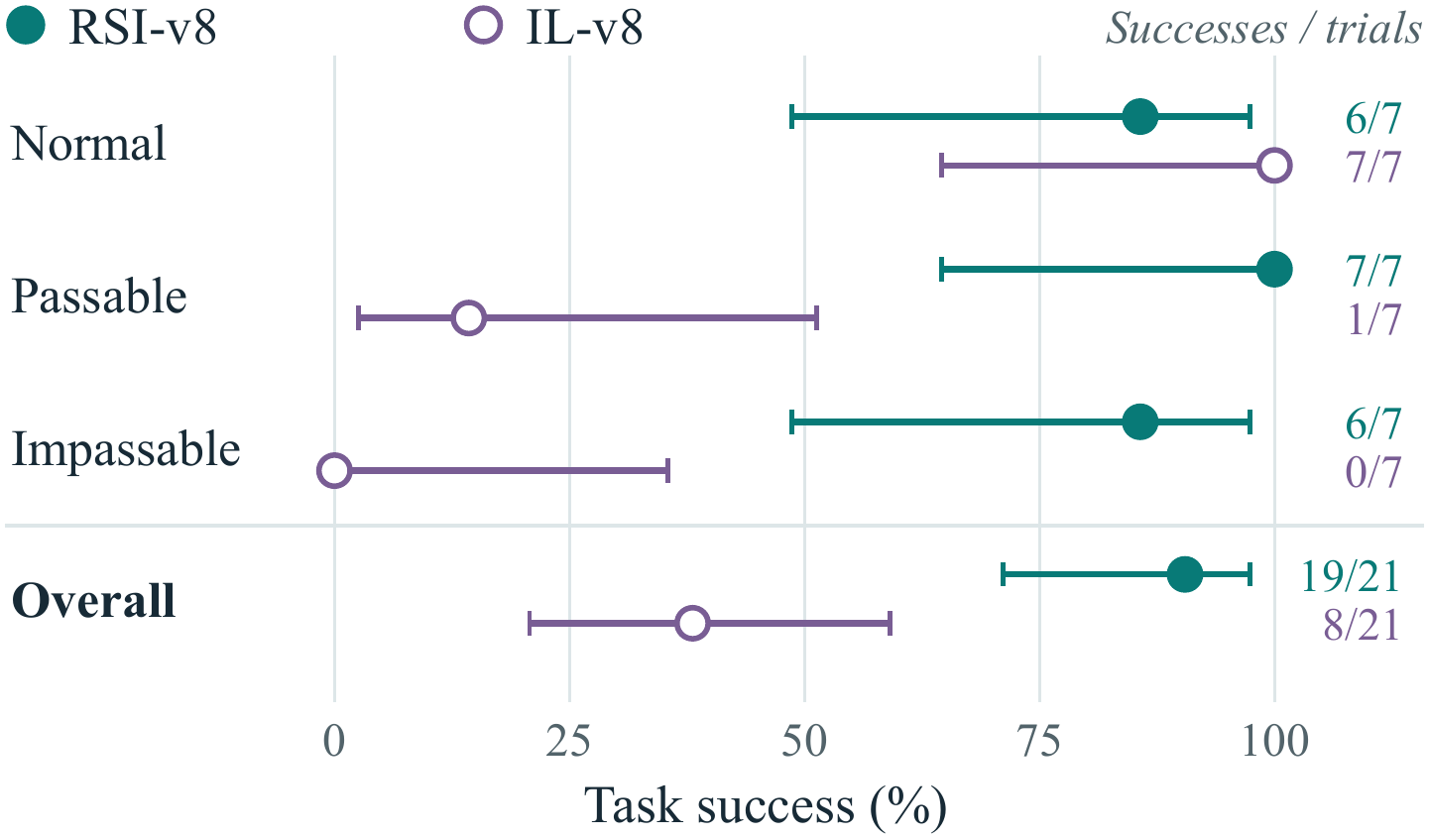}
\caption{\revised{Task success across navigation conditions for the two final deployments. Points show observed proportions and horizontal intervals show two-sided 95\% Wilson score confidence intervals. Counts are shown at right. Intervals describe uncertainty within each historical batch.}}
\label{fig:task-success-forest}\end{figure}

\revised{The two final controllers differed most at narrowings (Fig.~\ref{fig:task-success-forest}). At passable narrowings, RSI-v8 completed six more crossings than IL-v8. The operator interrupted five of the six unsuccessful IL-v8 attempts. At impassable narrowings, RSI-v8 also had six more successes, this time because the operator judged the return of control appropriate. In a normal lumen, the difference was one trial in favor of IL-v8.}

\revised{Overall, RSI-v8 succeeded in 19/21 trials (90.5\%, 95\% CI 71.1--97.3\%) and IL-v8 in 8/21 (38.1\%, 95\% CI 20.8--59.1\%) in separate, non-randomized batches. To understand the difference at impassable narrowings, we examined when each controller could first hand over and what ended autonomous motion.}

\subsection{Decision Opportunities and Termination Mechanisms}
\begin{figure}[t]\centering
\includegraphics[width=\columnwidth]{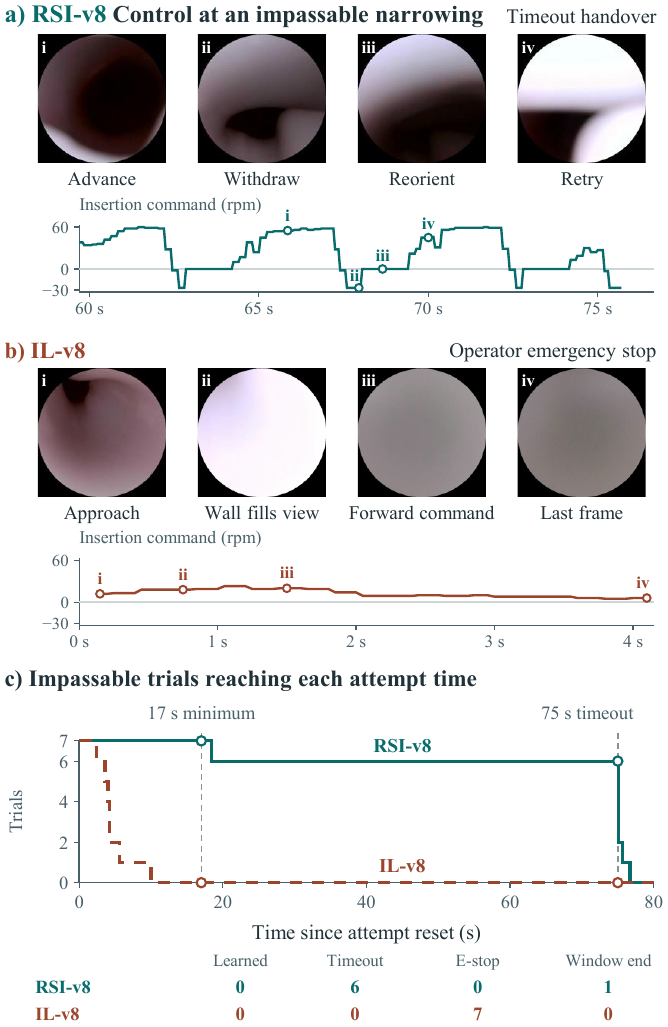}
\caption{Opportunity to hand over at an impassable narrowing. \textbf{a,b)} Insertion commands share a speed scale. Frame times are relative to each recording. \textbf{c)} Curves count trials reaching each attempt age after the first recorded reset. At 17~s the time condition is met. Window end denotes a recording ending without handover or emergency stop.}
\label{fig:events}\end{figure}

\begin{figure}[t]\centering
\includegraphics[width=\columnwidth]{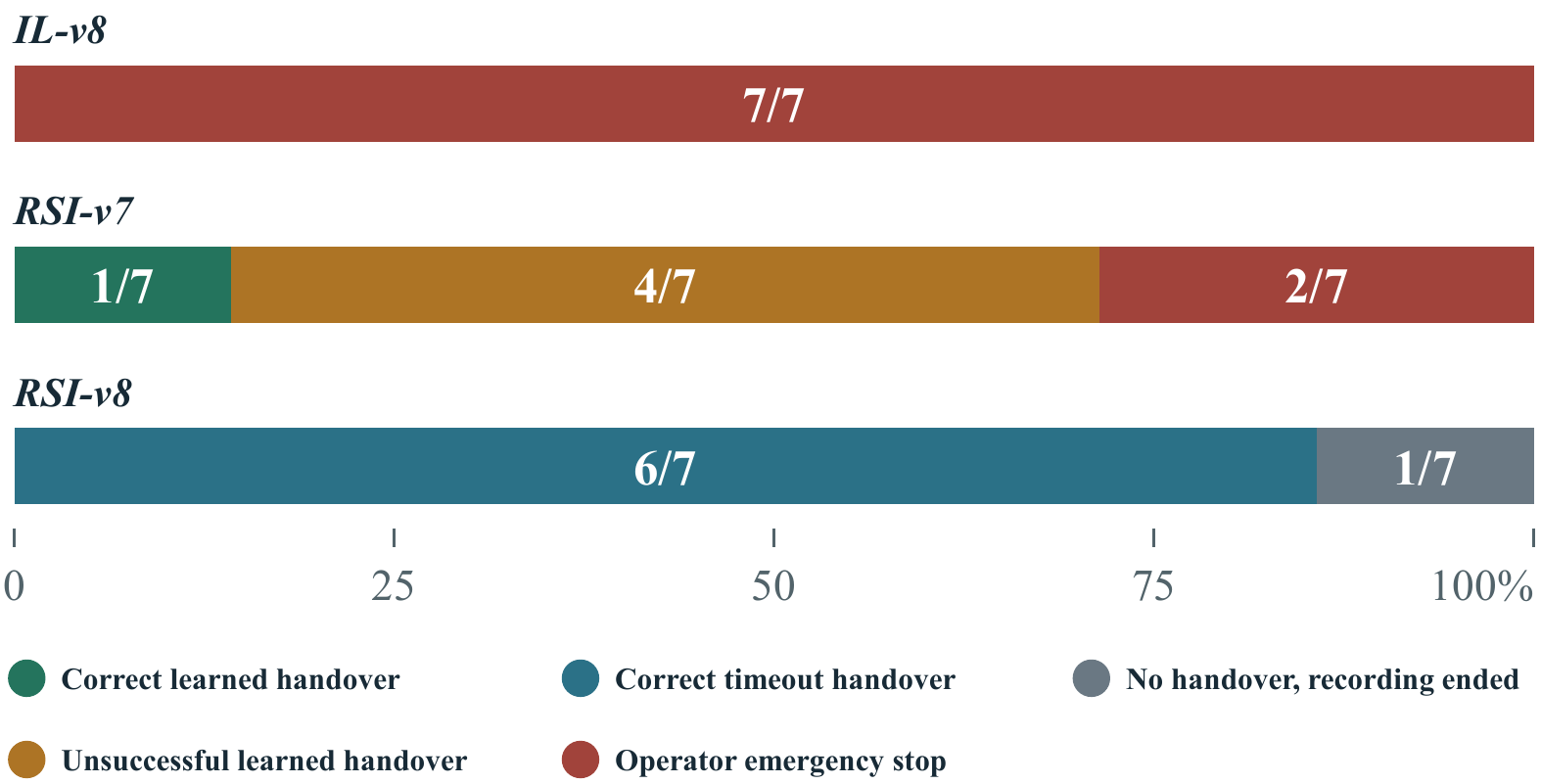}
\caption{\revised{How the seven trials at impassable narrowings ended in each deployment. Correct denotes a handover that the operator judged appropriate. Recording end excludes operator emergency stops.}}
\label{fig:impassable-termination}\end{figure}

\begin{table}[!t]\centering
\caption{A. RSI-v7 candidates within scored recordings. B. Impassable trials by controller, with mutually exclusive endings.}
\label{tab:trigger}
{\providecommand{\clockrevision}{}\tableface\fontsize{8}{9.6}\selectfont\color{rInk}
\setlength{\tabcolsep}{2.6pt}
\noindent\makebox[\linewidth][l]{\bfseries\color{rTeal}A\quad\color{rInk}In-window replay of RSI-v7 candidates}\par\smallskip
\begin{tabularx}{\linewidth}{@{}Xrrr@{}}
\toprule
Scored condition & Candidates & Vetoed & Retained\\
\midrule
Normal & 0 & 0 & 0 \\
Passable & 3 & 0 & 3 \\
Impassable & 5 & 0 & 5 \\
\bottomrule
\end{tabularx}
\medskip\par
\noindent\makebox[\linewidth][l]{\bfseries\color{rTeal}B\quad\color{rInk}Impassable physical trials}\par\smallskip
\begin{tabularx}{\linewidth}{@{}Xrrr@{}}
\toprule
Timing & RSI-v7 & \textbf{RSI-v8} & IL-v8\\
\midrule
Median recording (s) & 19.7 & 78.7 & 4.6 \\
Recording range (s) & 6.8\textendash{}33.1 & 19.1\textendash{}80.8 & 3.4\textendash{}10.4 \\
Max. attempt age (s) & {\clockrevision 31.2} & {\clockrevision 76.7} & {\clockrevision 10.0} \\
Attempt age $\geq 17$ s & {\clockrevision 6/7} & {\clockrevision 7/7} & {\clockrevision 0/7} \\
Attempt age $\geq 75$ s & {\clockrevision 0/7} & {\clockrevision 6/7} & {\clockrevision 0/7} \\
\midrule
Termination & RSI-v7 & \textbf{RSI-v8} & IL-v8\\
\midrule
Learned handover & 5/7 & 0/7 & 0/7 \\
\rowcolor{rTint}Timeout handover & 0/7 & \textbf{6/7} & 0/7 \\
Operator emergency stop & 2/7 & 0/7 & 7/7 \\
Window end only & 0/7 & 1/7 & 0/7 \\
\midrule
Operator-scored success & 1/7 & \textbf{6/7} & 0/7 \\
\bottomrule
\end{tabularx}
\smallskip\par\fontsize{7.5}{9.2}\selectfont\color{rSlate}
{\clockrevision\raggedright Attempt ages start at the first logged zero within each recording. Window end only means that no handover or emergency stop was recorded. Median recording duration was 78.7~s for RSI-v8 and 4.6~s for IL-v8. Two IL-v8 recordings showed 19.4~s on the attempt clock before its first reset. After that reset, the maximum attempt ages in those trials were 10.0 and 2.4~s.\par}}

\end{table}

\revised{Neither final controller produced an appropriate learned handover at an impassable narrowing (Table~\ref{tab:decision-metrics}). Their opportunities to do so differed. After the first recorded reset, all seven RSI-v8 trials reached the 17-s minimum. In every IL-v8 trial at an impassable narrowing, the operator stopped the robot before it reached that point (Fig.~\ref{fig:events}, Table~\ref{tab:trigger}B). How IL-v8 would have responded with more time remains unknown.}

\revised{RSI-v8 handed over only once more than RSI-v7 at impassable narrowings, yet the operator judged five more handovers appropriate (Fig.~\ref{fig:impassable-termination}). In RSI-v7, learned scores triggered all five handovers, of which the operator judged one appropriate. In RSI-v8, the 75-s timeout triggered all six handovers, and the operator judged all six appropriate. At those six instants, the failed-crossing score \(q\) never exceeded 0.018, far below the 0.50 threshold for learned handover.}

\subsection{Decision--Outcome Discrepancies}
\begin{figure}[!t]\centering
\includegraphics[width=\columnwidth]{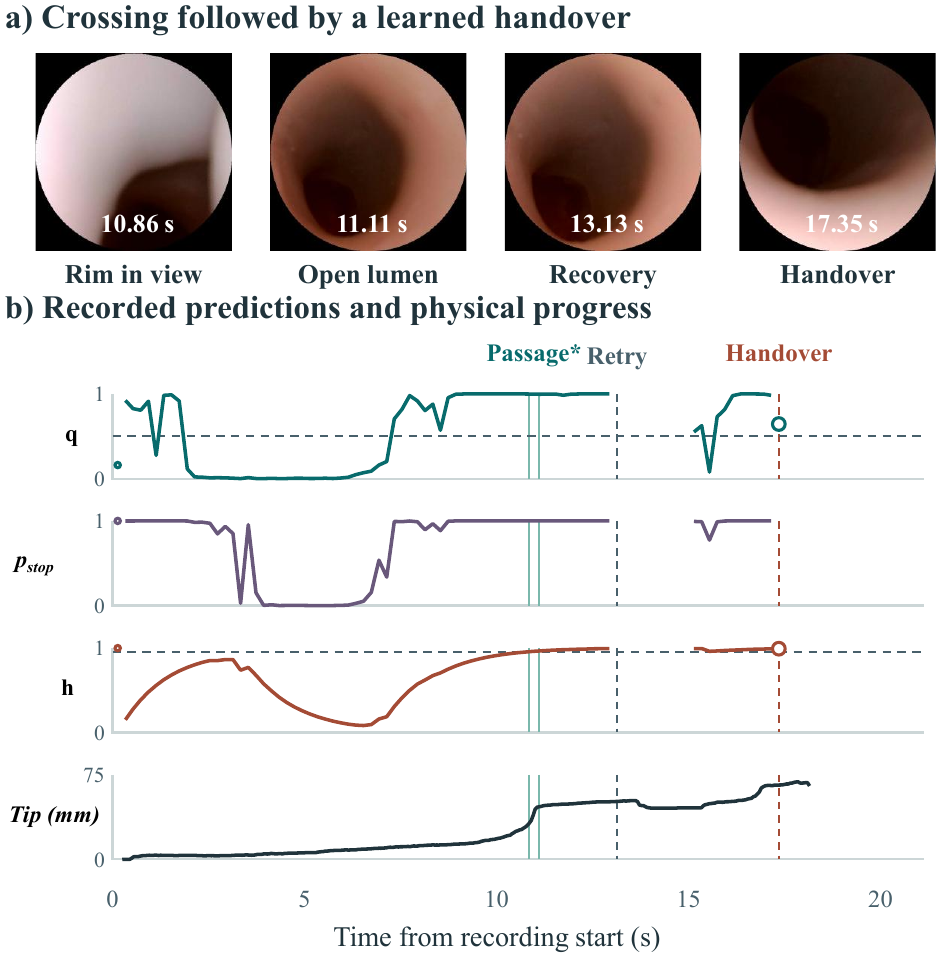}
\caption{Operator-reported crossing and a learned handover in RSI-v8. \textbf{a)} Frames bracket apparent passage at 10.86--11.11~s and show the tip during recovery and handover. \textbf{b)} Green lines mark the visual estimate (*). Gray and rust lines indicate disengagement at 13.1~s and handover at 17.4~s. Labels give frame times. Event markers use log timestamps. Both are relative to recording start. Traces show the failed-crossing score \(q\), relative stop score \(p_{\rm stop}\), smoothed score \(h\), and tip displacement from the first tracking sample. Dashes mark thresholds. Circles mark the scores at handover (\(h=0.990\), \(q=0.645\)). Gaps indicate missing samples or an attempt reset.}
\label{fig:postpass}\end{figure}

\begin{figure}[t]\centering
\includegraphics[width=\columnwidth]{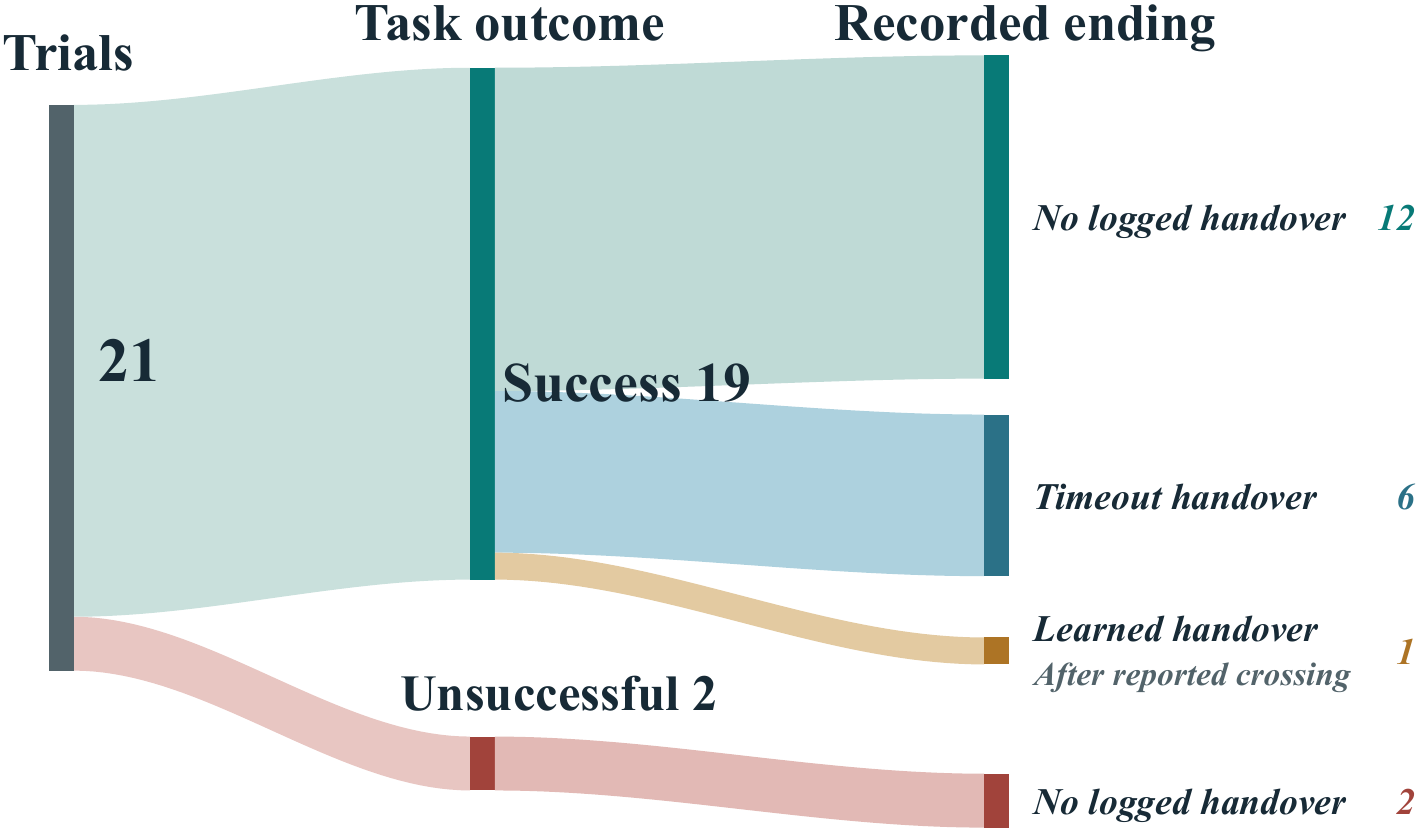}
\caption{\revised{Task outcomes and handover triggers across all 21 RSI-v8 trials. Flow width represents trial count. Both unsuccessful trials ended without a recorded handover.}}
\label{fig:rsi-v8-attribution-flow}\end{figure}

\begin{table}[!t]\centering
\caption{RSI-v8 trial outcomes and handovers. Of 14 trials without a recorded handover, 12 succeeded and two failed. The final row is a subset of the successful crossings.}
\label{tab:attribution}
{\tableface\fontsize{7.6}{9.3}\selectfont\setlength{\tabcolsep}{2pt}
\begin{tabularx}{\linewidth}{@{}Xrrrr@{}}\toprule
Measure & Normal & Pass. & Impass. & Total \\
\midrule
\multicolumn{5}{@{}l}{\emph{Operator-scored task outcome}}\\
Task success & 6/7 & 7/7 & 6/7 & 19/21 \\
Task failure & 1 & 0 & 1 & 2 \\
\midrule
\multicolumn{5}{@{}l}{\emph{Termination and intervention}}\\
Learned handover & 0 & 1 & 0 & 1 \\
Timeout handover & 0 & 0 & 6 & 6 \\
Operator emergency stop & 0 & 0 & 0 & 0 \\
No logged handover & 7 & 6 & 1 & 14 \\
\midrule
\multicolumn{5}{@{}l}{\emph{Overlap with a successful crossing}}\\
Crossing with learned handover & 0 & 1 & 0 & 1 \\
\bottomrule\end{tabularx}\par}
\end{table}

In the \emph{crossing--stop case}, the operator reported a successful crossing. In the same trial, learned scores triggered a handover. We classified the appropriateness of that handover as \emph{indeterminate}.

The narrowing rim was still visible at 10.86~s. By 11.11~s, the view had opened into the lumen (Fig.~\ref{fig:postpass}a). During this interval, electromagnetic tracking measured 14.8~mm of tip displacement and the contact proxy fell from 0.103 to 0.037. The change in view provides a visual estimate of passage. Tracking confirmed motion but could not locate the tip relative to the crossing plane. The operator provided no passage timestamp, and the external footage could not be synchronized to this trial.

The learned disengagement score triggered withdrawal at 13.1~s. Both score conditions for handover were satisfied when the attempt clock reached the 17-s minimum (Fig.~\ref{fig:postpass}b). The runtime handed over at that check, 17.4~s into the recording. With the other inputs fixed, the failed-crossing score of 0.645 would have passed a threshold of 0.60 and failed one of 0.65. This comparison concerns only that instant.

\revised{The same success label carried different information about handover timing (Fig.~\ref{fig:rsi-v8-attribution-flow}, Table~\ref{tab:attribution}). At an impassable narrowing, a successful trial required the operator to judge the handover appropriate. In the crossing--stop case, passage alone earned the success label. The operator's report therefore established task completion while leaving the timing of handover unresolved.}

\revised{In the unsuccessful RSI-v8 trial at an impassable narrowing (Fig.~\ref{fig:setup}a), the runtime triggered three disengagements. The operator reported continued advance against the wall. The recording ended at an attempt age of 18.4~s without a handover.}

\subsection{Fixed-Weight Counterfactual Analysis}\label{sec:rule-result}
The added category check retained all eight RSI-v7 handover candidates, including all four handovers that the operator scored as unsuccessful at impassable narrowings (Table~\ref{tab:trigger}A). Even the lowest failed-crossing score among the eight candidates was 0.993, well above the new threshold of 0.50.

Three candidates rejected in software tests fell outside the scored RSI-v7 recordings. In a successful RSI-v8 crossing, the runtime also logged a category rejection at an attempt age of 7.6~s. Both rules would have withheld handover then because each required at least 17~s. These observations leave the difference in task success between the two deployments unexplained.

\subsection{Physical Recovery Behavior}
\begin{figure*}[t]\centering
\includegraphics[width=\textwidth]{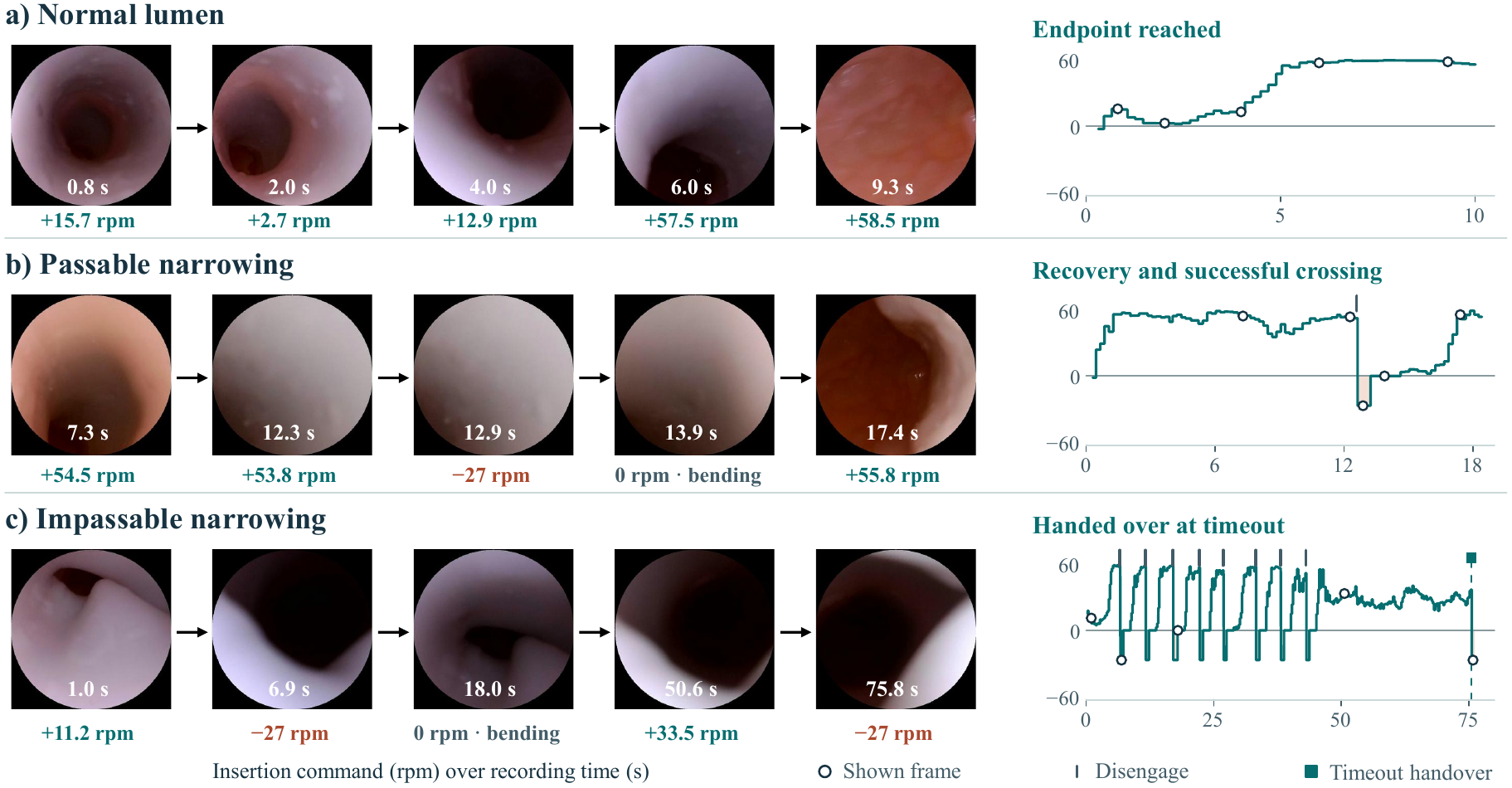}
\caption{Physical trajectories in three RSI-v8 trials. Circles link the endoscopic views to signed insertion commands in revolutions per minute (rpm). Negative values indicate withdrawal. \textbf{a)} The robot reached the normal endpoint. \textbf{b)} At 12.6~s the robot withdrew, bent the tip with insertion paused, and then advanced to cross the narrowing. \textbf{c)} After eight disengagements, the runtime triggered handover 75.5~s after recording began, at an attempt age of 75.1~s. The frame at 75.8~s shows the withdrawal command after handover was triggered. The axes use separate time scales. Each trace ends at the last autonomous command.}
\label{fig:episodes}\end{figure*}

\revised{Five runtime disengagements occurred across three of the seven successful RSI-v8 crossings. Their timing determined what they could tell us about recovery. In Fig.~\ref{fig:episodes}b, the robot withdrew, reoriented the tip, and crossed on the next approach. In the crossing--stop case (Fig.~\ref{fig:postpass}), withdrawal followed apparent passage. In the latter sequence, the withdrawal came too late to explain the apparent passage.}

\revised{At the impassable narrowing in Fig.~\ref{fig:episodes}c, the robot disengaged eight times before the timeout returned control. Across the six RSI-v8 trials that ended in an operator-approved timeout handover, the runtime logged 60 disengagements, all triggered by the learned disengagement score. In each trial, the timer triggered the handover.}

\revised{The highest smoothed stop score \(h\) at timeout was 0.391 (Table~\ref{tab:paired-triggers}). Even without the category check, the learned rule would still have required \(h>0.95\) for 4~s. At those six instants, the stop score alone ruled out a learned handover.}

\begin{table}[!t]\centering
\caption{Disengagements and handover scores in the six RSI-v8 trials with appropriate timeout handovers at impassable narrowings.}
\label{tab:paired-triggers}
{\tableface\color{rInk}\fontsize{7.7}{9.4}\selectfont\setlength{\tabcolsep}{2.2pt}
\begin{tabular*}{\linewidth}{@{\extracolsep{\fill}}lrrrrr@{}}
\toprule
& \multicolumn{2}{c}{Event counts} & \multicolumn{3}{c}{At handover}\\
\cmidrule(lr){2-3}\cmidrule(l){4-6}
Trial & \shortstack[r]{Learned\\disengagements} & \shortstack[r]{Timeout\\handovers} & \shortstack[r]{Attempt\\age (s)} & \(h\) & \(q\)\\
\midrule
1 & 8 & 1 & 75.1 & 0.000 & 0.000 \\
2 & 10 & 1 & 75.1 & 0.020 & 0.018 \\
3 & 8 & 1 & 75.1 & 0.000 & 0.000 \\
4 & 10 & 1 & 75.7 & 0.281 & 0.002 \\
5 & 12 & 1 & 75.1 & 0.391 & 0.000 \\
6 & 12 & 1 & 76.7 & 0.000 & 0.000 \\
\midrule
\textbf{Total} & \textbf{60} & \textbf{6} & \textemdash & \textemdash & \textemdash\\
\bottomrule
\end{tabular*}\par\smallskip
{\fontsize{7.5}{9.2}\selectfont\color{rSlate}\raggedright
The learned handover rule requires a smoothed stop score \(h>0.95\) for 4~s and a failed-crossing score \(q\geq0.50\). Each row counts disengagements before handover in one trial.\par}}

\end{table}

\begin{figure}[!t]\centering
\includegraphics[width=\columnwidth]{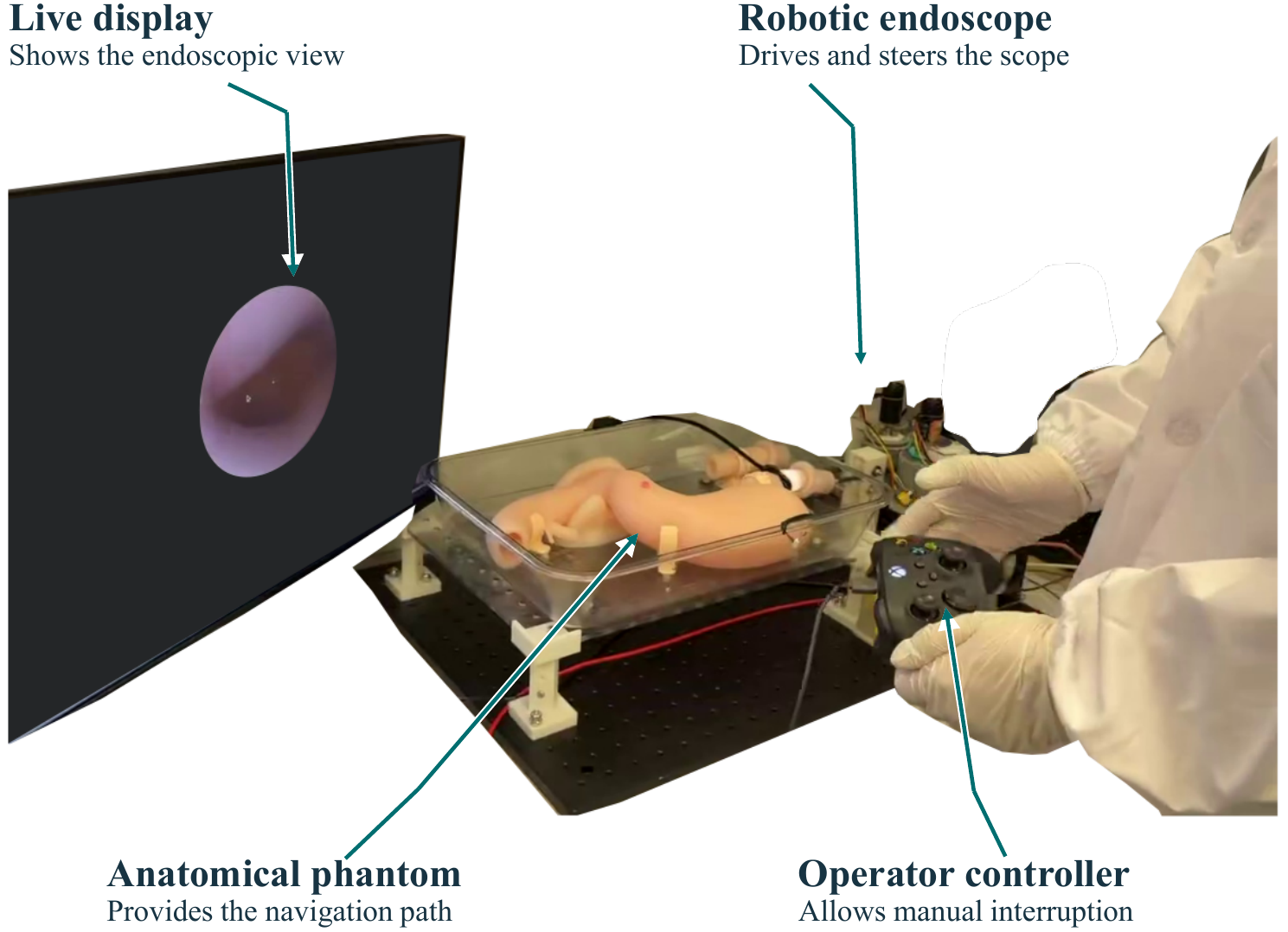}
\caption{Human supervision during evaluation. The operator monitors the endoscopic view as the drive advances the instrument through the phantom. The handheld controller lets the operator interrupt motion independently of the autonomous handover rule.}
\label{fig:supervisedbench}\end{figure}

The operator could also stop the drive using the handheld controller (Fig.~\ref{fig:supervisedbench}). We counted these emergency stops separately from autonomous handovers.

\section{Discussion}

\subsection{System Performance versus Learned Autonomy}
\revised{A learned handover success rate of zero has two meanings here. When an operator intervenes before 17~s, the learned pathway has yet to reach its minimum decision time. When a robot retries until timeout, we can examine how its predictions evolved while it had time to act.}

\revised{Attribution identifies the trigger of a particular action. Estimating how much each component contributed to the overall success rate would require controlled comparisons. Reporting the time available for a decision lets us interpret an early interruption without asking the operator to delay it.}

\subsection{Decision Attribution for Recursive Improvement}
\revised{A timeout handover confirms that the safeguard worked when the operator judged it appropriate. Crediting every action in that trial equally could reinforce continued pushing along with useful recovery maneuvers. An agent could examine how the scores changed as attempts failed. Persistently low failed-crossing scores would prompt a review of the policy inputs or targets. A useful prediction suppressed by the runtime would prompt a review of the rule.}

\revised{A controlled test could give two revision agents the same initial controller, trial budget, and deployment protocol. One would receive task outcomes alone. The other would also receive the source and timing of interventions and the physical response to each retry. Independent review could test whether the additional feedback improves handover timing even when task success is similar.}

\subsection{Implications for Future Learning Objectives}
\revised{The crossing--stop case suggests a possible mismatch between the prediction targets and the decision at hand. The category head predicts how a demonstration ends, and the event-time head predicts future passage or abandonment. Whether the tip has already crossed is a question about its current state. The cause of the high scores remains unresolved in this single case. Independently annotated passage times would allow us to examine how both scores change across the crossing.}

\revised{Recognizing when to disengage from contact and deciding when to abandon an approach require evidence over different time horizons. A local contact event can justify withdrawal, while the decision to hand over depends on whether successive approaches have restored meaningful progress. The disengagement count alone cannot tell us whether another approach was worthwhile.}

\revised{Multimodal progress-residual fusion anticipates operator retreat from images, commands, and tip motion~\cite{ng2026multimodal}. One test would compare a controller using the current view with one that also uses three-dimensional geometry, proprioception, and the progress made on earlier attempts. Independent annotations of passage and handover at unseen narrowings would help assess when a change of approach restores progress and when it delays a necessary handover.}

\subsection{Experimental Limitations and Generalizability}
\revised{Each condition contributed seven trials per deployment. A single outcome therefore changes a condition-specific success rate by 14.3 percentage points. The Wilson intervals describe uncertainty within these small samples. The branches ran in separate, non-randomized sessions and differed in the feedback and revisions allowed. The comparison cannot isolate a causal effect of the coding agent, policy learning, or runtime changes.}

\revised{The operator assigned the condition, judged passage and attempt sufficiency, and could interrupt a trial. Independent masked adjudication and synchronized reference times for passage were unavailable. Both branches ran on one evaluation robot in phantoms. The trial records neither identify distinct narrowing geometries nor verify that the physical setup was reset to the same configuration each time. Generalization to new geometries, devices, and clinical settings remains to be tested.}

\section{Conclusion}
\revised{When a robotic endoscope retries or hands over, what triggered the decision, and did the physical situation warrant it? We studied these questions across 252 physical phantom trials. In 63 of those trials, the DAH linked controller events to tip motion, endoscopic images, and operator assessments.}

\revised{At impassable narrowings, the learned disengagement score repeatedly triggered withdrawal in the six RSI-v8 trials with appropriate handovers. The 75-s timeout ended autonomous execution in all six. The only learned handover in RSI-v8 followed an operator-reported crossing. The crossing counted as a success, while the appropriateness of stopping remained indeterminate. In fixed-weight replay, all eight earlier handover candidates remained eligible under the revised rule.}

\revised{The ability to interrupt a single approach leaves open whether the policy can recognize when to stop trying. The next challenge is to use progress across attempts to distinguish completed passage, a worthwhile retry, and the need to yield control.}

\section*{Acknowledgment}
\revised{OpenAI Codex, configured with the gpt6-astra model at maximum reasoning effort, served as the coding agent for the supervised controller-revision process described in Section~\ref{sec:supervised-rsi}. ChatGPT (OpenAI) assisted with language editing and generated illustrative icons used in the overview and system diagrams. The authors reviewed all outputs and remain responsible for the final manuscript and its scientific content.}

\bibliographystyle{IEEEtran}
\bibliography{references,ieee-control}
\end{document}